\documentclass[conference,compsoc]{IEEEtran}
\IEEEoverridecommandlockouts
\usepackage{fontspec}
\newfontfamily\arabicfont[Script=Arabic,Extension=.ttf,UprightFont=*-Regular,BoldFont=*-Bold,ItalicFont=*-Italic,BoldItalicFont=*-BoldItalic]{Amiri}
\newcommand{\ar}[1]{{\arabicfont\beginR #1\endR}}
\usepackage[nocompress]{cite}
\usepackage{amsmath,amssymb}
\usepackage{graphicx}
\usepackage{booktabs}
\usepackage{multirow}
\usepackage{xcolor}
\usepackage{url}

\newcommand{\new}[1]{#1}

\begin{document}

\title{Text-Only Self-Training for Arabic Dialect Speech Synthesis: 
Where an ASR Verifier Helps and Where It Cannot}

\author{\IEEEauthorblockN{Zeyad Asayed\IEEEauthorrefmark{1}, Hossam Elsafty\IEEEauthorrefmark{1}\IEEEauthorrefmark{2}\IEEEauthorrefmark{3}, Farizeh Aldabbas\IEEEauthorrefmark{1}\IEEEauthorrefmark{2}\IEEEauthorrefmark{3}, David Berghaus\IEEEauthorrefmark{2}\IEEEauthorrefmark{3}, Rafet Sifa\IEEEauthorrefmark{1}\IEEEauthorrefmark{2}\IEEEauthorrefmark{3}}
\IEEEauthorblockA{\IEEEauthorrefmark{1}University of Bonn, Bonn, Germany\\
\IEEEauthorrefmark{2}Lamarr-Institute for Machine Learning and Artificial Intelligence, Bonn, Germany\\
\IEEEauthorrefmark{3}Fraunhofer IAIS, Sankt Augustin, Germany}}

\maketitle

\begin{abstract}
Open text-to-speech (TTS) models now accept Arabic dialect tags, but their output is still often hard to understand.
We test a simple, data-light fix: the model reads dialect transcripts (text only), an off-the-shelf speech recognizer (ASR) keeps the best of four takes per sentence, and the model is fine-tuned on its own kept takes.
We apply this to five dialects (Egyptian, Saudi, Gulf, Moroccan, Tunisian), two architectures (a masked discrete-token model and a flow-matching model), and to both a general multilingual base and dialect-specialized bases.
Word error rate falls in every setting, significantly in 5 of 8, without hurting predicted quality or dialect identity, including on models already fine-tuned on dialect speech, and two recognizers not used in training confirm the drop in most settings.
The verifier is also the limit: replacing it with a dialect-trained ASR, masking misrecognized words, or selecting takes with a phoneme recognizer does not help, and a controlled test shows that neither a phoneme recognizer nor a diacritizing ASR reliably hears word-initial vowels.
\new{Our results suggest that correct vowels have to come from real dialect speech in the base model rather than from ASR-filtered self-training.}
\end{abstract}


\section{Introduction}

Arabic is a family of spoken dialects that differ in vocabulary, morphology and vowels, while most written Arabic omits short vowels altogether.
Recent multilingual TTS models expose dialect tags \cite{omnivoice}, and dialect-specific models have been released \cite{chen2026habibilayingopensourcefoundation}, but dialect speech data with clean recordings remains scarce, and in-the-wild data (broadcast, podcasts) is noisy. \new{Arabic is generally a resource-poor language for natural language processing \cite{10371891}, and dialect data is scarce even in written form, which earlier work addresses by building large labelled dialect datasets \cite{Elsafty_Abdou_Deußer_Pielka_Bauckhage_Sifa_2025}.}

A recent line of work improves TTS with feedback from a speech recognizer: by keeping the best of several self-generated takes and distilling them into the model \cite{asaria2026reliableneuralcodectexttospeechasr}, by selecting preferred and rejected takes with ASR error \cite{kotoge-sasaki-2026-data}, or by using ASR error as a reinforcement-learning reward \cite{11460913,cui2025glmttstechnicalreport,zhu2026pronunciationorientedreinforcementlearningjapanese,w3ar}.
None of these studies Arabic, and none asks what the verifier can and cannot see in a dialect. \new{In these methods the recognizer acts as external knowledge from another modality: a model trained to map speech to text supplies the supervision signal for a model that maps text to speech. This raises the question of how far this cross-modal knowledge carries for Arabic dialects, and where it runs out.}
This matters for Arabic in particular: a standard ASR outputs undiacritized text, so a verifier that compares words cannot tell a correct vowel from a wrong one. \new{Diacritics are a known difficulty for Arabic recognition beyond speech: they are one reason why recognizing Arabic text in images remains hard, a problem recently studied for both specialized OCR systems and multimodal models \cite{11402448}.}

We ask three questions.
\textbf{(Q1)} Does text-only, ASR-filtered self-training improve Arabic dialect TTS, across dialects, architectures, and bases that already speak the dialect?
\textbf{(Q2)} Can a better verifier (a dialect-trained ASR, word-level masking, or a phoneme recognizer) improve on it?
\textbf{(Q3)} Can automatic verifiers hear the vowel errors that native listeners notice?

Our contributions:
\begin{itemize}
\item A study of ASR-filtered self-training on five Arabic dialects, two TTS architectures and three base models, with paired significance tests on held-out human test sets (Section~\ref{sec:main}).
\item Negative results for three verifier refinements, including a dialect-trained ASR as the judge (Section~\ref{sec:verifier}).
\item A controlled test showing that a phoneme recognizer and a diacritizing ASR do not reliably detect word-initial vowels, which \new{suggests} why self-training does not fix pronunciation (Section~\ref{sec:vowels}).
\item A comparison of open Egyptian TTS models under one protocol (Section~\ref{sec:external}).
\end{itemize}

\section{Related Work}

\paragraph{ASR feedback for TTS}
Asaria et al.~\cite{asaria2026reliableneuralcodectexttospeechasr} generate several takes per sentence with English neural-codec TTS models, keep those that Whisper transcribes correctly, and distill them back, almost removing catastrophic failures.
TKTO \cite{kotoge-sasaki-2026-data} generates five Japanese takes per sentence, labels the lowest-CER take with the correct reading as preferred, and trains with token-level preference optimization.
Align2Speak \cite{11460913} adapts a multilingual TTS to new low-resource languages with GRPO and rewards that include ASR CER.
GLM-TTS \cite{cui2025glmttstechnicalreport} uses CER among four GRPO rewards, Zhu et al.~\cite{zhu2026pronunciationorientedreinforcementlearningjapanese} compute CER in the kana domain to fix Japanese readings, and W3AR \cite{w3ar} derives word-level rewards from ASR attention.
FPO \cite{11316389} labels mispronunciations automatically with timestamped Whisper and optimizes fine-grained preferences.
Our filtering recipe follows Asaria et al.~\cite{asaria2026reliableneuralcodectexttospeechasr}; what is new is its study on Arabic dialects, on dialect-specialized bases, and the analysis of what the verifier misses. \new{Concretely, we extend this line of work in three ways: (i) we apply ASR-filtered self-training to five Arabic dialects, which none of the works above covers and where the recognizer itself is weak; (ii) we show that it still helps models that were already fine-tuned on dialect speech, and on a second architecture; and (iii) we test whether a better or more specific recognizer can replace the standard one, and find where any recognizer-based check fails, namely on vowels that Arabic writing leaves out.}

\paragraph{Arabic and dialect TTS}
Habibi \cite{chen2026habibilayingopensourcefoundation} trains unified and dialect-specialized Arabic TTS models with flow matching \cite{chen-etal-2025-f5} on repurposed ASR corpora; ASR is used for data filtering and evaluation, not as a training signal.
ArVoice \cite{arvoice} is a multi-speaker Modern Standard Arabic corpus that includes synthetic speech.
For Chinese dialects, Qwen-Audio-3.0-TTS \cite{xiang2026qwenaudio30ttsfreelycontrollablehighly} adds a dialect-classification reward in reinforcement learning.

\section{Method}
\label{sec:method}

Given a pretrained TTS model $M$ with a dialect tag $d$ and a set of dialect transcripts $T$ (text only), we:
\begin{enumerate}
\item generate $K{=}4$ takes per transcript $t\in T$ with different random seeds;
\item transcribe every take with Whisper-large-v3 \cite{pmlr-v202-radford23a} and compute its character error rate (CER) against $t$, after removing diacritics from both;
\item keep, per transcript, the take with the lowest CER if CER $\le 0.15$;
\item fine-tune $M$ on the kept (take, transcript) pairs with its normal training loss.
\end{enumerate}
No recorded speech is used for training.
The same recipe is applied to every dialect and base model.

\section{Experimental Setup}

\paragraph{Base models}
\textbf{OmniVoice} \cite{omnivoice}, a diffusion-language-model-style TTS model that predicts masked discrete audio tokens with Arabic dialect language IDs (arz, ars, afb, ary, aeb), used zero-shot without a reference voice.
\textbf{VoiceTut-TTS}\footnote{\url{https://huggingface.co/mohammedaly22/VoiceTut-TTS}}, an OmniVoice checkpoint fine-tuned on Egyptian speech.
\textbf{Habibi} specialized Saudi and Moroccan models \cite{chen2026habibilayingopensourcefoundation} (F5-TTS flow matching), prompted with the reference voice shipped with Habibi.
OmniVoice models are fine-tuned for 2{,}000 steps (learning rate $10^{-5}$, 2 GPUs); Habibi models for about 1{,}000 updates (learning rate $10^{-5}$).

\paragraph{Data}
Table~\ref{tab:data} lists the transcript sources and held-out test sets.\footnote{\url{https://huggingface.co/datasets/HuggingPanda/Saudi_Podcasts_ASR}, \url{https://huggingface.co/datasets/ArabicSpeech/MGB-3}}
Only the transcripts of the training sources are used.
Each test set has 100 utterances with human recordings, and no test sentence occurs in the transcripts used for self-training (Table~\ref{tab:data}).

\begin{table}[!t]
\centering
\caption{Data Sources}\label{tab:data}
\footnotesize
\setlength{\tabcolsep}{3pt}
\begin{tabular}{lll}
\toprule
Dialect & Transcripts (train) & Test (human speech) \\
\midrule
Egyptian & MGB-3$^d$ & MGB-3, held out$^d$ \\
Saudi & Saudi Podcasts$^a$ & SADA \\
Gulf & Omnilingual afb & Omnilingual afb$^b$ \\
Moroccan & Omnilingual ary & Omnilingual ary$^c$ \\
Tunisian & TuniFra & LinTO \\
\bottomrule
\end{tabular}
\par\vspace{3pt}{\footnotesize Sources: MGB-3 \cite{8268952}, SADA \cite{SADA2022}, Omnilingual \cite{omnilingualasrteam2025omnilingualasropensourcemultilingual}, TuniFra \cite{choux-etal-2025-tunifra}, LinTO \cite{naouara2025lintoaudiotextualdatasets}. $^a$Hugging Face dataset HuggingPanda/Saudi\_Podcasts\_ASR, split into chunks of about 20 words. $^b$The corpus has no afb test split; 100 utterances were held out and their transcripts excluded from self-training. $^c$65 of 100 test sentences; the other 35 also occur in the training transcripts and are excluded. $^d$Hugging Face dataset ArabicSpeech/MGB-3, train split: 1{,}878 transcripts for self-training and 100 disjoint utterances for testing.\par}
\end{table}

\paragraph{Metrics}
\textbf{WER}: Whisper-large-v3 transcripts of the generated speech against the input text (diacritics removed), averaged per sentence.
\textbf{NISQA} \cite{nisqa}: predicted naturalness MOS.
\textbf{Dialect ID}: probability of the target dialect from an MMS-based classifier (5 dialect groups)\footnote{\url{https://huggingface.co/badrex/mms-300m-arabic-dialect-identifier}} and a HuBERT-based classifier (18 countries)\footnote{\url{https://huggingface.co/IbrahimAmin/hubert-arabic-spoken-dialect-classifier}}.
\textbf{PER/VER}: phone and vowel-substitution error rates of a wav2vec2 Arabic phoneme recognizer\footnote{\url{https://huggingface.co/MostafaMaroof/wav2vec2-arabic-phoneme-asr}}, computed against the same recognizer's output on the human recording.
All comparisons are paired over the same sentences with the Wilcoxon signed-rank test; one seed per sentence.

\section{Results}

\subsection{Self-training across dialects and models}
\label{sec:main}

\begin{table*}[!t]
\centering
\caption{Text-Only Self-Training, Before $\rightarrow$ After: Per-Sentence WER (\%) and NISQA on Held-Out Human Test Sets}\label{tab:main}
\footnotesize
\begin{tabular}{llrrcccc}
\toprule
Dialect & Base (architecture) & Transcripts & Kept & WER $\downarrow$ & $p$ & NISQA $\uparrow$ & $p$ \\
\midrule
Egyptian & OmniVoice (masked) & 1{,}878 & 1{,}553 & 23.0 $\rightarrow$ \textbf{20.1} & .006 & 4.73 $\rightarrow$ 4.72 & .79 \\
Egyptian & VoiceTut (masked, Egyptian FT) & 1{,}878 & 1{,}570 & 27.5 $\rightarrow$ \textbf{24.0} & .006 & 4.70 $\rightarrow$ \textbf{4.78} & .008 \\
Saudi & OmniVoice (masked) & 1{,}878 & 1{,}835 & 41.7 $\rightarrow$ \textbf{35.5} & .002 & 4.44 $\rightarrow$ \textbf{4.61} & .002 \\
Saudi & Habibi SAU (flow matching) & 1{,}000 & 959 & 35.2 $\rightarrow$ \textbf{29.0} & .002 & 3.78 $\rightarrow$ 3.72 & .09 \\
Gulf & OmniVoice (masked) & 209 & 200 & 28.2 $\rightarrow$ 27.4 & .051 & 4.83 $\rightarrow$ 4.79 & .72 \\
Moroccan$^\dagger$ & OmniVoice (masked) & 515 & 402 & 56.3 $\rightarrow$ 54.3 & .24 & 4.61 $\rightarrow$ 4.65 & .19 \\
Moroccan$^\dagger$ & Habibi MAR (flow matching) & 515 & 480 & 42.6 $\rightarrow$ 40.3 & .08 & 4.96 $\rightarrow$ 4.94 & .37 \\
Tunisian & OmniVoice (masked) & 1{,}878 & 1{,}413 & 48.5 $\rightarrow$ \textbf{41.2} & $<$.001 & 4.38 $\rightarrow$ 4.43 & .34 \\
\bottomrule
\end{tabular}
\par\vspace{3pt}{\footnotesize 100 test sentences per setting; $^\dagger$65 sentences whose text does not occur in the training transcripts. $p$: paired Wilcoxon. Bold: significant improvement ($p<0.05$).\par}
\end{table*}

Table~\ref{tab:main} answers Q1.
Self-training lowers WER in every setting, significantly in 5 of 8.
The gains hold on the dialect-specialized bases: VoiceTut, already fine-tuned on Egyptian speech, improves from 27.5\% to 24.0\% WER with higher NISQA, and Habibi's Saudi model from 35.2\% to 29.0\%.
NISQA never drops significantly.
Dialect-ID probabilities do not drop significantly in any setting (the closest case is VoiceTut, MMS 0.97 $\rightarrow$ 0.96, $p=0.055$), and some rise: the HuBERT probability of Egyptian for OmniVoice goes from 0.74 to 0.85 ($p=0.002$) and of Saudi for Habibi from 0.12 to 0.31 ($p<10^{-8}$) (Table~\ref{tab:did}).
The gains are small and not significant for Gulf and Moroccan, the two dialects with the fewest training transcripts (200 to 480 kept takes).
Moroccan also has the weakest verifier: Whisper's WER on the human test recordings is 80.7\% for Moroccan, against 41.0\% for Egyptian, 49.1\% for Gulf, 66.5\% for Saudi and 78.3\% for Tunisian.
Tunisian improves strongly (48.5\% $\rightarrow$ 41.2\%) with an almost equally weak verifier but three times as many kept takes as Moroccan, so a weak verifier alone does not explain the small Moroccan gain; the amount of transcript text may matter as much.

\begin{table*}[!t]
\centering
\caption{Dialect-ID Probability of the Target Dialect, Before $\rightarrow$ After Self-Training}\label{tab:did}
\footnotesize
\begin{tabular}{llcccc}
\toprule
Dialect & Base & MMS & $p$ & HuBERT & $p$ \\
\midrule
Egyptian & OmniVoice & 0.93 $\rightarrow$ 0.92 & .40 & 0.74 $\rightarrow$ 0.85 & .002 \\
Egyptian & VoiceTut & 0.97 $\rightarrow$ 0.96 & .055 & 0.98 $\rightarrow$ 0.99 & .55 \\
Saudi & OmniVoice & 0.88 $\rightarrow$ 0.87 & .62 & 0.40 $\rightarrow$ 0.34 & .34 \\
Saudi & Habibi SAU & 0.89 $\rightarrow$ 0.89 & .12 & 0.12 $\rightarrow$ 0.31 & $<$.001 \\
Gulf & OmniVoice & 0.99 $\rightarrow$ 0.99 & .77 & 0.50 $\rightarrow$ 0.56 & .13 \\
Moroccan$^\dagger$ & OmniVoice & 0.99 $\rightarrow$ 1.00 & .98 & 0.83 $\rightarrow$ 0.89 & .16 \\
Moroccan$^\dagger$ & Habibi MAR & 0.89 $\rightarrow$ 0.84 & .26 & 0.54 $\rightarrow$ 0.56 & .75 \\
Tunisian & OmniVoice & 0.79 $\rightarrow$ 0.81 & .99 & 0.56 $\rightarrow$ 0.59 & .42 \\
\bottomrule
\end{tabular}
\par\vspace{3pt}{\footnotesize Same sentences as Table~\ref{tab:main}. MMS: dialect group (Egyptian, Gulf, Maghrebi); HuBERT: country (Gulf: UAE, Kuwait, Qatar, Oman summed; Tunisian: Algeria, Libya, Morocco, Mauritania summed, as the classifier has no Tunisia label). $p$: paired Wilcoxon.\par}
\end{table*}
\begin{table*}[!t]
\centering
\caption{Per-Sentence WER (\%) Before $\rightarrow$ After Self-Training by Three Recognizers}\label{tab:judges}
\footnotesize
\begin{tabular}{lcccccc}
\toprule
Setting & MMS & $p$ & Cohere & $p$ & Whisper & $p$ \\
\midrule
Egyptian OmniVoice & 54.2 $\rightarrow$ \textbf{48.2} & $<$.001 & 19.7 $\rightarrow$ \textbf{17.3} & .01 & 16.8 $\rightarrow$ \textbf{14.5} & .01 \\
Egyptian VoiceTut & 60.2 $\rightarrow$ \textbf{55.6} & $<$.001 & 17.5 $\rightarrow$ \textbf{15.9} & .006 & 17.7 $\rightarrow$ \textbf{14.4} & .002 \\
Saudi OmniVoice & 63.6 $\rightarrow$ \textbf{57.9} & .002 & 32.1 $\rightarrow$ \textbf{26.6} & $<$.001 & 30.7 $\rightarrow$ \textbf{26.7} & .009 \\
Saudi Habibi & 64.1 $\rightarrow$ \textbf{57.7} & .003 & 26.4 $\rightarrow$ \textbf{20.0} & $<$.001 & 27.0 $\rightarrow$ \textbf{19.7} & $<$.001 \\
Gulf OmniVoice & 31.4 $\rightarrow$ \textbf{27.8} & .004 & 9.4 $\rightarrow$ 9.6 & .69 & 10.0 $\rightarrow$ 9.5 & .26 \\
Moroccan$^\dagger$ OmniVoice & 63.3 $\rightarrow$ 60.6 & .16 & 23.5 $\rightarrow$ 21.4 & .22 & 44.6 $\rightarrow$ 40.9 & .07 \\
Moroccan$^\dagger$ Habibi & 50.5 $\rightarrow$ \textbf{46.4} & .007 & 21.0 $\rightarrow$ \textbf{18.6} & .005 & 30.7 $\rightarrow$ \textbf{27.6} & .010 \\
Tunisian OmniVoice & 68.3 $\rightarrow$ \textbf{63.1} & $<$.001 & 42.3 $\rightarrow$ \textbf{37.9} & .003 & 46.0 $\rightarrow$ \textbf{38.5} & $<$.001 \\
\bottomrule
\end{tabular}
\par\vspace{3pt}{\footnotesize Same test sentences as Table~\ref{tab:main}. All text is normalized the same way (diacritics such as \ar{ـَ ـِ ـُ ـْ ـّ}, punctuation and non-Arabic characters removed; \ar{أ إ آ ٱ} mapped to \ar{ا}, \ar{ى} to \ar{ي}, \ar{ة} to \ar{ه}), so Whisper values differ from Table~\ref{tab:main}. $p$: paired Wilcoxon, uncorrected. Bold: significant improvement ($p<0.05$).\par}
\end{table*}

\paragraph{Independent recognizers}
Whisper both filters the takes and scores them, so we also transcribed the test speech with two separate recognizers that play no part in training: MMS\footnote{\url{https://huggingface.co/facebook/mms-1b-all}} and Cohere-Speech-Tashkeel-2B (diacritics removed).
WER falls in 8 of 8 settings by MMS (significantly in 7) and in 7 of 8 by Cohere (significantly in 6; Gulf is flat, 9.4\% $\rightarrow$ 9.6\%, $p=0.69$); Moroccan OmniVoice is not significant by either (Table~\ref{tab:judges}).
Most of the gain therefore carries over to recognizers the models never saw during self-training.

\subsection{Can a better verifier help?}
\label{sec:verifier}

On Egyptian OmniVoice (same pool of four takes per transcript), we compare the standard filter with three refinements:
(A) choosing takes with a dialect-trained Whisper\footnote{\url{https://huggingface.co/oddadmix/whisper-large-v3-arabic-dialectal-v2}};
(B) keeping takes up to CER 0.5 but masking the training loss on frames of words Whisper misrecognized (17.4\% of frames);
(C) choosing takes by phone error rate against the noisy human recording of the same transcript, with and without masking frames of vowel substitutions.

None of the refinements beats the standard filter (Table~\ref{tab:verifier}).
The dialect-trained judge mostly changes which judge the model pleases: compared with the standard filter, it is worse by the standard judge on NileTTS text (+2.4 WER points, $p=0.04$) and its gains by the dialect judge are not significant.
Word masking is not significantly different on any measure.
Phoneme-based selection picks a different take than CER in 74\% of sentences, yet PER and VER do not change significantly (all $p\ge0.07$).
The same holds on VoiceTut: a dialect-ASR filter is worse than the standard one (MGB-3 WER $p=0.03$), and a second round of self-training adds nothing ($p=0.91$).

\subsection{Can verifiers hear vowels?}
\label{sec:vowels}

In Egyptian, ``yesterday'' is written \ar{امبارح} without vowels and pronounced \ar{إِمبارح} (\textit{imbare\d{h}}); in informal listening by one listener (an author), OmniVoice said \ar{أُمبارح} (\textit{umbare\d{h}}), while VoiceTut and its self-trained version said \ar{إِمبارح}.
We ran two checks on two automatic vowel checkers, the phoneme recognizer and a diacritizing ASR (Cohere-Speech-Tashkeel-2B\footnote{\url{https://huggingface.co/NAMAA-Space/Cohere-Speech-Tashkeel-2B}}).

\paragraph{Noise floor}
We compared 50 clean studio clips with the same clips after a codec round trip or added noise.
Since the speech is identical, a reliable checker should report no vowel changes.
The phoneme recognizer reports vowel substitution rates of 6.2\% (codec), 10.8\% (background speech, 10\,dB SNR) and 17.8\% (white noise, 5\,dB); the diacritizing ASR reports 6.3\%, 12.5\% and 10.0\%.
These rates are as large as the differences we would need to detect between models.

\begin{table}[!tb]
\centering
\caption{Verifier Variants (Egyptian OmniVoice, MGB-3 Test Text)}\label{tab:verifier}
\footnotesize
\begin{tabular}{lccc}
\toprule
Model & WER std / dia $\downarrow$ & PER $\downarrow$ & VER $\downarrow$ \\
\midrule
Zero-shot & 23.8 / 31.6 & .440 & .243 \\
Standard filter & \textbf{20.5} / 30.3 & .444 & .243 \\
(A) dialect ASR & 22.1 / 29.7 & n/a & n/a \\
(B) word masking & 21.1 / 29.6 & n/a & n/a \\
(C) phoneme select & 21.4 / n/a & .435 & .243 \\
(C) + vowel mask & 20.7 / n/a & .437 & .248 \\
\bottomrule
\end{tabular}
\par\vspace{3pt}{\footnotesize Corpus WER by standard / dialect-trained Whisper; n/a: not measured. PER/VER: phone / vowel-substitution error against the human recording.\par}
\end{table}

\begin{table}[!tb]
\centering
\caption{Open Egyptian TTS Models on MGB-3 Test Text}\label{tab:external}
\footnotesize
\setlength{\tabcolsep}{3pt}
\begin{tabular}{lcccc}
\toprule
Model & WER $\downarrow$ & VER $\downarrow$ & P(EGY) $\uparrow$ & NISQA $\uparrow$ \\
\midrule
OmniVoice & 23.8 & .243 & .93 / .74 & 4.73 \\
+ self-training & \textbf{20.5} & .243 & .92 / .85 & 4.72 \\
VoiceTut & 28.6 & .230 & .97 / .98 & 4.70 \\
+ self-training & 24.7 & \textbf{.228} & .96 / \textbf{.99} & 4.78 \\
Habibi EGY & 22.4 & .255 & .44 / .96 & 4.71 \\
Habibi Unified & 21.6 & .263 & .56 / .86 & \textbf{4.90} \\
NAMAA Egyptian & 44.4 & .260 & .92 / .98 & 4.61 \\
Chatterbox Egyptian & 43.6 & .248 & .83 / .92 & 4.39 \\
\bottomrule
\end{tabular}
\par\vspace{3pt}{\footnotesize Corpus WER by standard Whisper; P(EGY) by MMS / HuBERT. Habibi lists MGB-3 among its training corpora and uses a reference voice.\par}
\end{table}

\paragraph{Word-initial vowels}
We generated 8 takes each of the sentence \ar{إِمبارح رُحت السوق} (kasra \ar{ـِ} on the first letter) and \ar{أُمبارح رُحت السوق} (damma \ar{ـُ}).
By ear (same listener), all 8 damma takes say \textit{um}.
The phoneme recognizer output the phone /u/ for 2 of these 8; the diacritizing ASR wrote the damma \ar{ـُ} in 0 of 8.
Of the kasra takes, one clearly says \textit{im} by ear; the phoneme recognizer output /i/ there, while the diacritizing ASR wrote no vowel mark.

Neither checker is reliable enough to select or reject takes on vowels, which is consistent with the null result of (C).
\new{The one model that we heard say \ar{إِمبارح} correctly, VoiceTut, was fine-tuned on Egyptian speech, and self-training kept it. With one word and one listener, this is consistent with, but does not establish, that correct vowels come from real dialect speech.}

\subsection{Open Egyptian TTS models}
\label{sec:external}

Table~\ref{tab:external} places our models among open Egyptian TTS models (NAMAA Egyptian\footnote{\label{fn:namaa}\url{https://huggingface.co/NAMAA-Space/NAMAA-Egyptian-TTS}}, Chatterbox Egyptian\footnote{\label{fn:chatter}\url{https://huggingface.co/oddadmix/chatterbox-egyptian-v0}}).
No external model reaches the WER of self-trained OmniVoice; the VoiceTut models score as most Egyptian and have the lowest vowel error.

\section{Discussion}
Text-only self-training needs nothing but transcripts and a dialect tag, and it lowered WER in every setting we tried, significantly in five of eight, on two architectures and on bases that already speak the dialect.
It is therefore a cheap step to add after any dialect fine-tuning.
Its reach is set by the verifier.
The gains were not significant where we had the fewest transcripts (Gulf, Moroccan); and since Whisper writes Arabic without short vowels, nothing in the loop rewards a correct vowel.
Our attempts to give the loop a better ear (a dialect ASR, word masking, phoneme selection) did not help, and the vowel test \new{suggests a reason}: current automatic checkers do not reliably hear the vowels that matter.
\new{Until such a checker exists, our evidence points to real dialect speech in the base model, as with VoiceTut, as the source of correct pronunciation, with self-training then lowering recognizer error rates without losing it.}

\section{Conclusion}
A TTS model can improve on Arabic dialects from text alone: fine-tuning on its own takes, filtered by an ASR verifier, lowered WER in all eight settings, significantly in five, across five dialects and two architectures, and most of this gain holds under two independent recognizers.
Better verifiers added nothing, and current automatic checkers do not reliably hear word-initial vowels, so \new{this approach makes speech easier for recognizers to transcribe, but we found no evidence that it corrects pronunciation.}
Future work should build verifiers that can hear vowels and test on more dialect text\new{, and should confirm the gains with native listeners}.

\section*{Limitations}
\label{sec:limits}
WER is measured with the same Whisper model that filters the training takes, so part of the gain may reflect speech that is easier for Whisper rather than for people; two other recognizers agree in most settings, but they are also machines, their p-values are uncorrected, and MMS has a high WER even on human recordings (63.7\% to 88.5\%). We have not yet run a listening test, and NISQA and dialect-ID classifiers are only proxies (the classifiers are also partly sensitive to recording channel). \new{Claims about perceived clarity and naturalness therefore need a blinded native-speaker study that measures intelligibility through transcription and rates naturalness separately.} \new{The dialect scores are coarse for some dialects: MMS only separates five dialect groups, and HuBERT has no Tunisia label, so for Tunisian we sum the scores of four other Maghreb countries, which can hide a shift toward a neighbouring dialect.}
Each test set has at most 100 sentences, generated with one seed each.
The Moroccan test split shares 35 of its 100 sentence texts with the training split, so we report the other 65; the Gulf corpus has no test split, so we held out 100 of its utterances and excluded them from self-training.
The vowel analysis covers one word and one listener\new{, and PER/VER compare the same phoneme recognizer's output on synthetic and human speech; since that recognizer already reports 6.2\% vowel substitutions between a recording and its codec copy, these scores are a rough guide, not a pronunciation measure. Several words, several annotators and manually annotated phoneme references would be needed to establish what self-training does to pronunciation.}
We self-train for one round with fixed hyperparameters; a second round did not help on VoiceTut, but we did not tune $K$, the CER threshold or the number of steps.

\section*{Ethics Statement}
Better dialect TTS could be misused for impersonation.
We do not clone any voice: OmniVoice models are run without a reference voice, and Habibi uses the example voice released with it.
Only transcripts of the training corpora are used, under their licences (SADA: CC BY-NC-SA 4.0; Omnilingual ASR corpus and LinTO: CC BY 4.0; TuniFra: CC BY-NC-ND 4.0; the Saudi Podcasts ASR dataset card states no licence). MGB-3 was obtained from the ArabicSpeech copy on Hugging Face, which states no licence; the human test recordings are used only for evaluation.

\section*{Acknowledgments}
This research has been partially funded by the Federal Ministry of Education and Research of Germany and the state of North-Rhine Westphalia as part of the Lamarr-Institute for Machine Learning and Artificial Intelligence.
\new{We used Claude (Anthropic) to write, run and debug the code for the experiments and analyses, to draft and edit the text of all sections, to search for related work, and to format tables and references. The authors defined the research direction, decided which experiments to run and which results to report, selected and approved every citation, directed and revised the paper's structure, claims and contributions, reviewed the code and results, made all final decisions on the content, and take full responsibility for the submitted work.}

\bibliographystyle{IEEEtran}
\bibliography{custom}

\end{document}